\documentclass[10pt,twocolumn,letterpaper]{article}

\usepackage[pagenumbers]{cvpr}

\usepackage{bm}
\usepackage{colortbl}
\usepackage{placeins}
\usepackage{multirow}
\usepackage{tikz}
\usetikzlibrary{calc,positioning,arrows.meta}
\definecolor{bestbg}{HTML}{FFF2CC}
\definecolor{secondbestbg}{HTML}{FCE5CD}
\definecolor{thirdbestbg}{HTML}{F8D7DA}
\usepackage{adjustbox}
\providecommand{\Ures}{U_{\mathrm{res}}}
\providecommand{\Uocc}{U_{\mathrm{occ}}}
\providecommand{\Upred}{U_{\mathrm{pred}}}

\definecolor{linkblue}{rgb}{0.21,0.49,0.74}
\usepackage[pagebackref,breaklinks,colorlinks,allcolors=linkblue]{hyperref}

\title{DUET: Separating Predictive Error and Observation Support in Dynamic Gaussian Splatting}

\author{Annamalai Lakshmanan\textsuperscript{1},
Wojciech Samek\textsuperscript{1,2},
Olaf Hellwich\textsuperscript{1}\\ \\
\textsuperscript{1} TU Berlin \qquad
\textsuperscript{2} Fraunhofer HHI
}

\begin{document}
\maketitle
\begin{abstract}
Dynamic Gaussian Splatting reconstructs time-varying scenes efficiently, but its renders do not indicate where predictions are likely to be inaccurate or where the training observations provide insufficient evidence. To study when the two failure modes separate and when they should be combined, we introduce DUET, a framework that attaches two post-hoc outputs to a frozen dynamic Gaussian reconstruction. One score estimates predictive error from model-derived uncertainty signals, and the other score measures observation support from training-view evidence. We evaluate each output against its corresponding task to understand whether predicting rendering error also reveals insufficient observation support. Across three backbones on DyCheck, the two signals capture different failure modes. The predictive error score is strong for ranking rendering error but weak in identifying lack of support, while the support score reaches $0.85$--$0.91$ AUROC against image-derived covisibility labels. The two signals become more aligned only under extremely sparse single-camera capture. At matched predicted error, newly acquired frames reduce L1 error by $17.7\times10^{-3}$ more in low-support regions than in well-supported ones, relative to a refinement-only control. On N3DV with five training cameras, predictive error scores approach random for detecting limited-redundancy regions, while the support score remains strong. We therefore recommend reporting the two separately and combining them for decisions that need both.

\end{abstract}

\section{Introduction}
\label{sec:intro}

3D Gaussian Splatting (3DGS) has gained attention in recent years as it combines high visual quality, efficient optimization, and real-time novel-view rendering~\cite{3dgsmain}. Dynamic Gaussian Splatting extends this representation to time-varying scenes~\cite{wu4dgs,yang20234dgs,mosca,worldtree}. These methods are able to reconstruct motion efficiently, but their predictions are usually deterministic, and they do not report how much rendering error to expect or whether a region was sufficiently observed. This distinction matters in applications like robot-assisted surgery, where these methods reconstruct deforming tissue from endoscopic video~\cite{surgicalgs}.  While an inaccurate prediction motivates inspecting the reconstruction, limited observation support raises the question of whether additional views would help. The two can be related, since insufficient observation can cause error, but well-observed regions can remain inaccurate too.

Prior work addresses uncertainty and observation coverage in Gaussian reconstruction from several angles. PRIMU~\cite{primu} and PPU~\cite{predictiveunc} estimate view-dependent rendering uncertainty, while NVF and GAVIS~\cite{xue2024nvf,xue2026gavis} use visibility to assess reliability for active mapping. USplat4D~\cite{usplat4d} uses recurring observations as anchors for motion propagation, and GraphiXS~\cite{yilmaz2026graphixs} incorporates data uncertainty into probabilistic dynamic reconstruction. PRIMU is closest to our setting because it combines error and coverage features in a single error predictor. However, it remains unclear whether predictive error and observation support are distinct reliability targets in dynamic reconstruction and whether success on one task transfers to the other. To the best of our knowledge, this paper presents the first systematic evaluation in dynamic Gaussian splatting that distinguishes predictive-error ranking from observation-support detection and tests whether observation support predicts reconstruction gains from newly acquired views beyond initial predicted and true error.

We conduct this evaluation with DUET, a post-hoc two-output framework for dynamic Gaussian reconstructions. Its predictive output combines residual, parameter-sensitivity, and deformation-derived signals with spatial and temporal context. Its support output aggregates training-view contributions along Gaussian trajectories while accounting for occlusion. The support score also serves as an occlusion-related input to predictive fusion, but remains available separately for downstream decisions. The support score and base signals use only training views, and fitting the predictive output additionally uses reference images withheld from reconstruction training to supervise rendering-error prediction.

We evaluate MoSca~\cite{mosca}, WorldTree~\cite{worldtree}, and 4DGS~\cite{wu4dgs} across DyCheck~\cite{dycheck}, NVIDIA Dynamic Scenes~\cite{nvidiady} under sparse and standard protocols, and N3DV~\cite{n3dv} using controlled camera subsets. The DyCheck comparison illustrates task-specific ranking behavior under the separately defined evaluation populations, the predictive fusion ranks rendering error strongly, while the support score better identifies unsupported regions. The two coincide only when missing observation is the dominant source of error, as under static single-camera capture, and separate as coverage grows. In a matched refinement-only control, low-support pixels benefited more from six randomly added frames, with their L1 reduction exceeding that of supported pixels by $17.7\times10^{-3}$ within deciles of initial predicted error and by $22.9\times10^{-3}$ within deciles of initial true error. We also assess selective prediction, support rejection, and support-stratified calibration. Our contributions are as follows.

\begin{enumerate}

\item We separate predictive-error ranking and observation-support detection as different tasks under one matched protocol, across three backbones and capture regimes.

\item We propose DUET, a post-hoc two-output framework for frozen dynamic Gaussian models with a fused predictive score and an occlusion-aware support score suiting different downstream decisions.

\item We show that low support predicts where additional frames help, even among pixels with the same predicted or true error.
    
\item On N3DV, we show that error predictors fail to identify regions seen by too few cameras as coverage grows, while the support score still does.

\end{enumerate}

\section{Related Work}

\paragraph{From dynamic rendering to reliability.}
Dynamic NeRFs model time through deformation or higher-dimensional scene
representations~\cite{dnerf,hypernerf}. Gaussian splatting enables efficient
compositing~\cite{3dgsmain}, with dynamic variants using deformation
fields~\cite{wu4dgs,hexplane}, 4D primitives~\cite{yang20234dgs}, motion
scaffolds~\cite{mosca}, or trajectories~\cite{ex4dgs}. Some other works address motion-aware
reconstruction~\cite{guo2025dr}, spatio-temporal segmentation
~\cite{Meng_2026_CVPR}, and grounded dynamic reconstruction
~\cite{wang2026ground4d}. Despite these advances, reliability generally remains
implicit in a deterministic render.

\textbf{Uncertainty in neural rendering.}
Static approaches learn predictive distributions~\cite{stochasticnerf,cfnerf},
photometric uncertainty~\cite{predictiveunc}, active-view
scores~\cite{activenerf}, parameter perturbations~\cite{bayesrays}, Fisher
sensitivity~\cite{fisherrf}, or dropout~\cite{sun2024ph}. Evidential NeRF models
aleatoric and epistemic uncertainty jointly~\cite{evidential}, while PRIMU
propagates primitive residual and coverage statistics~\cite{primu}. Uncertainty
also supports sparse-view and Bayesian reconstruction, SLAM, pruning, and
compression~\cite{Ma_2026_CVPR,tran2026varsplat,pup3dgs}. These
estimators are useful, but need not measure the same failure mode.

In dynamic scenes, uncertainty guides recurring-observation motion
anchors~\cite{usplat4d}, regularization~\cite{4dgswild}, gap
filling~\cite{otonari2026fillgs}, Gaussian-process deformation
modeling~\cite{gp4dgs}, probabilistic dynamic reconstruction~\cite{yilmaz2026graphixs}, and
occluded-human rendering~\cite{occludedhuman}. Prediction variation may track
current rendering error, whereas repeated visibility may primarily describe observation
support. We evaluate this distinction directly under a matched protocol, reporting predictive-error scores and observation support separately.

\textbf{Targets and decisions.}
Aleatoric uncertainty reflects observation variability, whereas epistemic uncertainty reflects limited data or uncertain parameters. The common estimators include heteroscedastic models, ensembles, and dropout~\cite{uncertainties,ensembles,galdropout,ddpn}. Visibility is related but distinct because in-frustum presence need not provide viewpoint diversity, and weak support need not imply large error. This matters for active mapping and view selection~\cite{activenerf,fisherrf,primu,xue2024nvf,xue2026gavis}, Gaussian
pruning~\cite{pup3dgs}, and selective prediction~\cite{geifman2017selective}. We therefore judge scores by whether they support error-based decisions or detect insufficient observation support.

\textbf{Calibration.}
Post-hoc calibration aligns scores with outcomes, while monotone
rescaling preserves their ranking~\cite{calibration}. Conformal prediction provides marginal coverage
under exchangeability~\cite{conformalpred}, and learned calibration has been
studied for static NeRFs~\cite{instantunc}. We apply split conformal scaling to
held-out dynamic residuals and report empirical coverage because video samples
remain spatially and temporally dependent.

\section{Method}
\label{sec:method}

\subsection{Overview}

\begin{figure*}[t]
    \centering
    \includegraphics[width=0.8\textwidth]{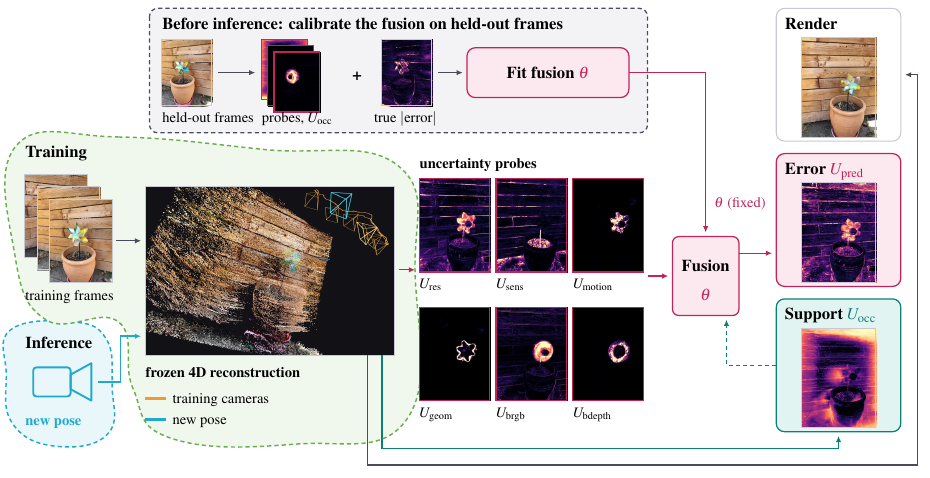}
    \caption{The proposed DUET analysis framework. The reconstruction is built with the training frames and frozen. We fuse six predictive probes from held-out frames with spatio-temporal context. The seventh post-hoc signal, $U_{\mathrm{occ}}$, is handled separately as the support output and is also supplied to the fusion. During inference, we report predictive error and observation support with the render. Brighter colors indicate higher values. (Scene: paper windmill of DyCheck.)}
    \label{fig:architecture}
\end{figure*}

DUET addresses two distinct targets. Task A is predictive-error ranking, which estimates which pixels are likely to have large rendering errors. Task B is observation support, meaning the evidence the training views provide about the scene content corresponding to that pixel. These targets need not coincide. A well-observed region can still be reconstructed inaccurately, while a weakly observed region may render plausibly. We estimate them with separate outputs, a predictive-error score and an occlusion-aware support map, and report both for downstream decisions. The reconstruction backbone remains frozen, and uncertainty estimation is post hoc. A rendered pixel is

\begin{equation}
\hat{\mathbf I}_{p}(t,v)
= \sum_{i=1}^{N} w_{ip}(t,v)\,\mathbf c_i(t,\mathbf d),
\qquad
w_{ip}=T_{ip}\alpha_i\mathcal G_i,
\label{eq:render}
\end{equation}

where $\mathcal G_i$ is the projected Gaussian footprint and $T_{ip}$ is front-to-back transmittance~\cite{3dgsmain,wu4dgs}. We render uncertainty attributes using the same compositing weights. Figure~\ref{fig:architecture} summarizes the framework. 

\subsection{Post-hoc Signals}

We construct six predictive probes and one support score, $U_{\mathrm{occ}}$, which estimates observation support and is reported also as a separate output. The support score is appended to the predictive fusion. We evaluate the signals to determine which failure modes they capture.
\begin{equation}
\left[
U_{\mathrm{res}},
U_{\mathrm{occ}},
U_{\mathrm{motion}},
U_{\mathrm{geom}},
U_{\mathrm{sens}},
U_{\mathrm{brgb}},
U_{\mathrm{bdepth}}
\right]^{\!\top}(p)
\label{eq:component_vector}
\end{equation}

These signals target residual mismatch ($U_{\mathrm{res}}$), occlusion-aware training-view support ($U_{\mathrm{occ}}$), deformation sensitivity ($U_{\mathrm{motion}}$), geometric sensitivity ($U_{\mathrm{geom}}$), and local parameter sensitivity ($U_{\mathrm{sens}}$), along with RGB and depth-band components.

\textbf{Residual signal.}
Motivated by residual-based uncertainty estimation in Gaussian
Splatting~\cite{primu,predictiveunc}, we attach a view-conditioned
residual-scale parameter to each Gaussian in the frozen reconstruction
and optimize only these added parameters using reconstruction residuals
from the training frames. This provides a transferable training-residual feature. Each Gaussian stores a three-channel base log-squared-scale
parameter $\ell^0_{i,c}$ and a first-order directional coefficient
$\mathbf a_{i,c}\in\mathbb R^3$. Let $\mathbf d_i(t,v)$ be the unit
direction from the camera center to the deformed Gaussian center.
We define
\begin{equation}
\begin{aligned}
\ell_{i,c}(t,v)
&=\ell^0_{i,c}
+\operatorname{clip}\!\left(
\mathbf a_{i,c}^{\top}\mathbf d_i(t,v),-4,4\right),\\
b_{i,c}(t,v)
&=\exp\!\left(\frac{\ell_{i,c}(t,v)}{2}\right).
\end{aligned}
\label{eq:view_conditioned_scale}
\end{equation}
An $\ell_2$ penalty of $10^{-3}$ regularizes $\mathbf a_{i,c}$.
This first-order basis changes only the residual scale while the
reconstruction and its color spherical harmonics remain frozen.
The rendered score is
\begin{equation}
U_{\mathrm{res}}(p)
=\frac{1}{3}\sum_c\sum_i w_{ip}\,
b_{i,c}(t,v).
\label{eq:residual_component}
\end{equation}
The three channels match the renderer's attribute interface sharing a scalar supervision target.
After compositing, we average them into the scalar
$U_{\mathrm{res}}(p)$ and optimize
\begin{equation}
\mathcal L_{\mathrm{L}}(e_p,U_{\mathrm{res}})
= \frac{e_p}{U_{\mathrm{res}}(p)+\epsilon}
+ \log\!\left(U_{\mathrm{res}}(p)+\epsilon\right),
\end{equation}
where $e_p$ is the mean absolute RGB residual. The loss fits the composited scale to observed training residuals~\cite{ddpn,heteroscedastic}, without identifying individual Gaussian contributions. $U_{\mathrm{res}}$ may reflect appearance noise, geometry error, deformation error and other model mismatch. We use unnormalized compositing without a background scale, so vanishing accumulated opacity also drives $U_{\mathrm{res}}$ toward zero for finite primitive scales. We therefore use it as one input to predictive fusion rather than a standalone estimate.

\textbf{Occlusion-aware support.}
Let $m_i(t,v)$ denote Gaussian $i$'s summed rendering contribution
over the pixels of training view $(t,v)$,
\begin{equation}
m_i(t,v)=\sum_{q\in\Omega_{t,v}}w_{iq}(t,v).
\end{equation}
We count the training views in which this contribution exceeds a fixed threshold,
\begin{equation}
n_i=\sum_{(t,v)\in\mathcal V_{\mathrm{train}}}
\mathbf{1}\!\left[m_i(t,v)\geq\tau\right],
\qquad \tau=0.1,
\end{equation}
and use its normalized form
$\hat n_i=n_i/\max(1,\max_j n_j)\in[0,1]$.
The count measures contributing training camera-time observations where the Gaussian's summed compositing weight exceeds $\tau=0.1$, accounting for opacity and occlusion. We render its composite the same way as any other primitive attribute,
\begin{equation}
\bar n(p)=\sum_i w_{ip}\,\hat n_i,
\label{eq:obs_count_composite}
\end{equation}
and take the negative of this rendered composite as the support-risk score,
\begin{equation}
U_{\mathrm{occ}}(p)=-\bar n(p).
\label{eq:view_component}
\end{equation}
We write this value as a risk with higher $U_{\mathrm{occ}}$ indicating lower support, arising from low training-view counts, low accumulated rendering weight, or both. Counts accumulate along Gaussian trajectories and measure overall evidence. Because $U_{\mathrm{occ}}$ is computed from the fitted Gaussians, it is only a proxy and can disagree with independent support labels. Floaters or misplaced geometry may accumulate training-view contributions even where the underlying scene content is unsupported. Related support ablations including projected-visibility and direction-diversity scores are reported in \cref{sec:supp_support}.

\textbf{Motion and geometry sensitivity.}
To measure deformation sensitivity, we perturb the frozen motion representation at inference and render $K=10$ stochastic passes. For 4DGS~\cite{wu4dgs}, we apply dropout to the deformation MLP~\cite{galdropout}. For MoSca~\cite{mosca} and WorldTree~\cite{worldtree}, we perturb and renormalize the motion-scaffold skinning weights. For these backbones, $U_{\mathrm{motion}}$ is mean RGB sample variance and $U_{\mathrm{geom}}$ is rendered depth sample variance. Ex4DGS~\cite{ex4dgs} instead uses rendered optical-flow and depth-gradient magnitudes as deterministic proxies.

\textbf{Parameter sensitivity.}
We follow FisherRF's use of diagonal rendering curvature for radiance-field uncertainty~\cite{fisherrf}, and estimate the diagonal sensitivity to per-Gaussian color or opacity perturbations using Rademacher Hutchinson probes~\cite{hutchinson1990,bekas2007diagonal}. We robustly percentile-scale and invert this sensitivity to obtain an uncertainty-oriented score before compositing it into $U_{\mathrm{sens}}$.

\textbf{Temporal bands.}
We compute temporal-band energy from rendered luminance and available depth channels using a $0.5$--$3$ Hz band at a nominal sampling rate of $30$ Hz, targeting short-term temporal variation while suppressing slower trends and high-frequency frame noise.

\subsection{Predictive Channel Fusion}

The prediction target is actual rendering error, measured as the mean
absolute RGB discrepancy between the rendered pixel and reference,
$e_p=\frac{1}{3}\sum_c|I_{p,c}-\hat I_{p,c}|$. We define the six-channel
vector
\begin{equation}
\mathbf z^{(6)}_p=
\left[U_{\mathrm{res}},U_{\mathrm{sens}},U_{\mathrm{motion}},
U_{\mathrm{geom}},U_{\mathrm{brgb}},U_{\mathrm{bdepth}}\right]^\top(p).
\end{equation}
The predictive output $U_{\mathrm{pred}}$ fuses these channels with spatial
and temporal context and the support score, as shown below.
\begin{equation}
U_{\mathrm{pred}}(p)=\hat s_p=g_\theta\!\left(
\left[\phi_{\mathrm{ST}}(\mathbf z^{(6)},p)^\top,
U_{\mathrm{occ}}(p)\right]^\top\right).
\end{equation}  
The spatio-temporal representation comprises six base channels, 24 local statistics (means and standard deviations over $3\times3$
and $9\times9$ windows), six spatial gradient magnitudes, and nine flow-aligned temporal features. Appending $U_{\mathrm{occ}}$ yields the 46-dimensional input to $U_{\mathrm{pred}}$, allowing the regressor to use observation support when predicting rendering error. Although support contributes to $U_{\mathrm{pred}}$, DUET preserves it as a separate output because a score trained to rank rendering error need not retain information about missing observations. Ablations of these components are reported in \cref{sec:supp_fusion}, and their cost in \cref{sec:supp_time}. We use histogram gradient-boosting regression, with matched fitting splits and hyperparameters for PRIMU and feature ablations. Per-scene fitting uses reference views excluded from reconstruction training while cross-scene fitting excludes the evaluated scene from predictor training.

\subsection{Frame Level Conformal Calibration}

We apply split conformal calibration~\cite{conformalpred} with $\alpha = 0.1$,
using $n = 60$ held-out frames per scene, disjoint from the fitting and evaluation
frames, as calibration units. We convert predictive scores $\hat s_p$ to positive scales,
$\sigma_p = \max(\hat{s}_p - m_{\text{cal}}, 0) + \epsilon$, where $m_{\text{cal}}$
is the minimum of $\hat s_p$ over calibration pixels and the constant baseline uses
$\sigma_p = 1$. For each calibration frame $f$, we compute
\begin{equation}
u_f = \mathrm{Quantile}_{1-\alpha}\{e_p/\sigma_p : p \in f\}, \quad \hat{q} = u_{(k)},
\end{equation}
where $\mathrm{Quantile}$ is the upper empirical quantile, $u_{(k)}$ is the $k$-th
smallest of $\{u_f\}$ and $k = \lceil (n+1)(1-\alpha) \rceil$, giving the bound
$B_\alpha(p) = \hat{q}\,\sigma_p$. Using frames as units avoids within-frame spatial
dependence. For exchangeable frames with probability of at least $1-\alpha$, a test frame
has at least a $(1-\alpha)$ fraction of its pixels covered. For support-stratified
(Mondrian) calibration~\cite{mondrian, mondrian1, mondrian2}, we partition pixels into tertiles
of $U_{\mathrm{occ}}$, with boundaries set on the calibration frames, and repeat the
procedure within each stratum, giving $B_\alpha(p) = \hat{q}_{b(p)}\,\sigma_p$. Temporal
dependence between frames weakens exchangeability, so we report empirical pixel coverage.

\section{Experiments and Results}
\label{sec:experiments}

\subsection{Setup}

\begin{table*}[!t]
\centering
\scriptsize
\caption{Uncertainty across MoSca, WorldTree, and 4DGS on DyCheck~\cite{dycheck}. Task A (Covis.) reports AUROC and AUSE and Task B (All) reports AUROC and AUPRC. mPSNR denotes mean peak signal-to-noise ratio. *USplat4D-MoSca scores use the official adaptation, and we reproduce it for the other backbones. The 3D baselines are ported while the dynamic baselines are reproduced according to the protocol. We highlight \colorbox{bestbg}{\strut \textbf{Best}}, \colorbox{secondbestbg}{\strut Second-best}, and \colorbox{thirdbestbg}{\strut Third-best} values per column. Scores are reported in $10^{-2}$ units. $^\dagger$PRIMU fov is an internal feature.}
\label{tab:dycheck-heldout-matched}
\resizebox{\textwidth}{!}{%
\setlength{\tabcolsep}{1.5pt}
\renewcommand{\arraystretch}{0.95}
\begin{tabular}{@{}l*{12}{c}@{}}
\toprule
& \multicolumn{4}{c}{MoSca~\cite{mosca} (mPSNR 19.32\,dB)}
& \multicolumn{4}{c}{WorldTree~\cite{worldtree} (mPSNR 19.75\,dB)}
& \multicolumn{4}{c}{4DGS~\cite{wu4dgs} (mPSNR 13.64\,dB)} \\
\cmidrule(lr){2-5} \cmidrule(lr){6-9} \cmidrule(lr){10-13}
& \multicolumn{2}{c}{Task A (Covis.)} & \multicolumn{2}{c}{Task B (All)}
& \multicolumn{2}{c}{Task A (Covis.)} & \multicolumn{2}{c}{Task B (All)}
& \multicolumn{2}{c}{Task A (Covis.)} & \multicolumn{2}{c}{Task B (All)} \\
\cmidrule(lr){2-3} \cmidrule(lr){4-5}
\cmidrule(lr){6-7} \cmidrule(lr){8-9}
\cmidrule(lr){10-11} \cmidrule(lr){12-13}
Method
& AUROC$\uparrow$ & AUSE$\downarrow$ & AUROC$\uparrow$ & AUPRC$\uparrow$
& AUROC$\uparrow$ & AUSE$\downarrow$ & AUROC$\uparrow$ & AUPRC$\uparrow$
& AUROC$\uparrow$ & AUSE$\downarrow$ & AUROC$\uparrow$ & AUPRC$\uparrow$ \\
\midrule
BayesRays~\cite{bayesrays}
& 39.5 & 69.6 & 52.7 & 29.8 
& 40.9 & 66.1 & 55.0 & 30.9
& 43.3 & 65.7 & \cellcolor{thirdbestbg}67.1 & 42.1 \\
FisherRF~\cite{fisherrf}
& 39.5 & 70.2 & 54.1 & 36.2 
& 42.8 & 64.9 & 59.3 & 40.0
& 44.0 & 65.5 & 64.3 & \cellcolor{thirdbestbg}45.2 \\
PH-Dropout~\cite{sun2024ph}
& 63.6 & 31.5 & 44.7 & 24.4 
& 63.0 & 30.6 & 45.0 & 23.5
& 59.8 & 45.2 & 56.4 & 30.7 \\
Ensemble
& 65.3 & \cellcolor{thirdbestbg}27.4 & 53.9 & 27.8 
& \cellcolor{thirdbestbg}64.3 & \cellcolor{secondbestbg}27.5 & 54.5 & 29.2
& 65.4 & 35.0 & 62.2 & 33.4 \\

\midrule
USplat4D*~\cite{usplat4d}
& 55.9 & 40.1 & 35.9 & 22.9 
& 53.3 & 42.0 & 29.5 & 21.4
& 58.7 & 43.4 & 46.3 & 26.5 \\
UA-4DGS~\cite{4dgswild}
& 62.0 & 33.3 & 46.6 & 29.1 
& 55.2 & 44.0 & 56.6 & 39.3
& 56.3 & 51.0 & 59.2 & 41.0 \\
GraphiXS~\cite{yilmaz2026graphixs}
& 55.4 & 39.5 & \cellcolor{thirdbestbg}82.4 & \cellcolor{thirdbestbg}69.0
& 53.4 & 42.2 & \cellcolor{thirdbestbg}82.4 & \cellcolor{thirdbestbg}64.7
& 57.9 & 43.8 & 64.8 & 39.0 \\
\midrule
PRIMU~\cite{primu}
& \cellcolor{secondbestbg}67.2 & \cellcolor{secondbestbg}25.1 & 67.4 & 48.0
& 64.1 & \cellcolor{thirdbestbg}28.0 & 70.5 & 48.8
& \cellcolor{secondbestbg}68.1 & \cellcolor{secondbestbg}29.8 & 52.0 & 28.1 \\
PPU~\cite{predictiveunc}
& 62.2 & 32.0 & 67.3 & 53.7
& 59.9 & 34.2 & 76.5 & 61.4
& 54.0 & 48.4 & 57.7 & 32.4 \\

\midrule
\shortstack[l]{$U_\mathrm{res}$ (ours)}
& \cellcolor{thirdbestbg}66.2 & 27.7 & 41.4 & 22.6 
& \cellcolor{secondbestbg}64.4 & 29.1 & 55.3 & 31.2
& \cellcolor{thirdbestbg}66.6 & \cellcolor{thirdbestbg}34.8 & 55.1 & 30.9 \\
\shortstack[l]{DUET: $U_\mathrm{occ}$}
& 54.0 & 41.5 & \cellcolor{bestbg}\textbf{90.7} & \cellcolor{bestbg}\textbf{80.5} 
& 53.3 & 42.2 & \cellcolor{bestbg}\textbf{87.1} & \cellcolor{bestbg}\textbf{66.2}
& 54.2 & 49.0 & \cellcolor{bestbg}\textbf{85.0} & \cellcolor{bestbg}\textbf{64.7} \\

\textit{Diag.}
PRIMU fov. $^\dagger$
& 49.7 & 53.2 & \cellcolor{secondbestbg}86.4 & \cellcolor{secondbestbg}73.6
& 49.8 & 53.0 & \cellcolor{secondbestbg}84.4 & \cellcolor{secondbestbg}66.1
& 46.8 & 60.1 & \cellcolor{secondbestbg}80.7 & \cellcolor{secondbestbg}61.1 \\
\shortstack[l]{DUET: $U_\mathrm{pred}$}
& \cellcolor{bestbg}\textbf{69.0} & \cellcolor{bestbg}\textbf{22.3} & 66.0 & 47.1 
& \cellcolor{bestbg}\textbf{66.7} & \cellcolor{bestbg}\textbf{24.2} & 65.4 & 47.4
& \cellcolor{bestbg}\textbf{72.1} & \cellcolor{bestbg}\textbf{24.6} & 52.3 & 26.8 \\
\bottomrule
\end{tabular}
}
\end{table*}

\textbf{Backbones and datasets.}
We evaluate DUET on seven DyCheck scenes~\cite{dycheck} using MoSca~\cite{mosca},
WorldTree~\cite{worldtree}, and 4DGS~\cite{wu4dgs}. We use the $2\times$-downsampled DyCheck~\cite{dycheck} videos of the seven fast-moving monocular scenes and their independently constructed covisibility masks. On NVIDIA Dynamic Scenes~\cite{nvidiady}, the sparse protocol trains on one camera across time, while the standard protocol distributes training images across cameras and timestamps. For dense multi-view analysis, we use six N3DV scenes~\cite{n3dv}, evaluating 4DGS and Ex4DGS~\cite{ex4dgs} with controlled camera subsets to study how capture density affects error ranking and support detection.

\textbf{Evaluation protocol.}
All primary DyCheck results use the official held-out cameras and assume access to target-scene reference images for predictor fitting. We reserve the first 20\% of frames in the official validation ordering as the fitting/development pool. From the remainder, we select 60 decision-calibration frames, allocated proportionally across cameras and spaced uniformly within each camera's ordered sequence. All remaining frames form the evaluation set. All methods within a backbone use matched evaluation frames, renders, masks and pixels. NVIDIA experiments separately evaluate cross-scene predictor fitting. We use two consistent pixel populations. \emph{Covis.} contains pixels marked
as supported by a covisibility protocol, while \emph{All} contains every valid pixel, including
non-covisible pixels. Both populations use exactly the same held-out frames. 

\textbf{Tasks and metrics.}
We evaluate two primary tasks, Task A (predictive-error ranking) and Task B (support detection). For Task A, pixels above the scene-median $\ell_1$ rendering error are treated as high-error predictions, and we report AUROC and AUSE averaged across scenes. For Task B, we report AUROC and AUPRC against independently defined non-covisibility labels (or limited-redundancy labels in N3DV). We complement ranking with decision-level evaluation. Selective prediction is measured using AURC~\cite{geifman2017selective,ding2020revisiting}, while Task B is also evaluated by the fraction of unsupported pixels removed at a fixed rejection budget. Conformal prediction is evaluated using empirical coverage and interval width relative to a calibrated constant baseline. Feature-preparation and end-to-end computational costs are reported separately in \cref{sec:supp_time}.

\textbf{Support-label protocols.}
Support labels are image-derived and independent of the evaluated reconstructions. While DyCheck uses official covisibility masks, NVIDIA uses RAFT correspondence~\cite{raft} with a forward-backward occlusion check similar to how they are generated in DyCheck. N3DV instead uses model-independent multi-view depth consistency. Task B marks non-covisible pixels positive on DyCheck and NVIDIA, and limited-redundancy pixels on N3DV with scores retaining their native direction. Negatively correlated scores may therefore fall below 50. Exact thresholds and label construction are given in \cref{sec:supp_support}.

\textbf{External Uncertainty Controls.} We compare against PRIMU~\cite{primu}, PH-Dropout~\cite{sun2024ph},
BayesRays~\cite{bayesrays}, UA-4DGS~\cite{4dgswild}, USplat4D~\cite{usplat4d},
FisherRF~\cite{fisherrf}, PPU~\cite{predictiveunc}, and GraphiXS~\cite{yilmaz2026graphixs}.
We adapt static estimators to frozen time-dependent Gaussian representations,
retaining their uncertainty objectives where applicable. UA-4DGS and USplat4D
are dynamic-scene methods, and GraphiXS is evaluated as a frozen-backbone confidence
adaptation.

For the full PRIMU regressor, primitive coverage and back-projected residual statistics are
accumulated after deformation at each training timestamp before fitting. For PH-Dropout, we apply opacity dropout to static and dynamic Gaussians and measure RGB variation across repeated
renders. FisherRF estimates sensitivity from rendering curvature, and PPU predicts
view-dependent uncertainty from residuals. BayesRays measures parameter
sensitivity on the frozen time-conditioned representation. The three-seed
ensemble measures variation across independently trained reconstructions.
For USplat4D and UA-4DGS, we use their dynamic-scene confidence definitions. Further implementation details are in \cref{sec:supp_baselines}. PRIMU is the strongest external control because its regressor, like ours, is
fit on held-out calibration views. We use the same calibration slice for both methods. 

\subsection{Predictive-Error Ranking (Task A) and Support Detection (Task B)}
\label{sec:monocular_results}

Table~\ref{tab:dycheck-heldout-matched} compares both tasks across three backbones. Since PRIMU outputs a single fused error score, we also extract its internal camera-coverage feature (PRIMU fov.) as a diagnostic. $U_{\mathrm{pred}}$ obtains the best Task~A AUROC and AUSE on all three, while $U_{\mathrm{occ}}$ obtains the best Task~B AUROC and AUPRC. This pattern is not specific to our outputs. Scores fitted or tuned for Task~A (PRIMU, the ensemble, PH-Dropout, and $U_{\mathrm{res}}$) trail $U_{\mathrm{occ}}$ on Task~B. The diagnostic PRIMU fov. feature and $U_{\mathrm{occ}}$ reach 0.81--0.91 on Task~B and 0.47--0.54 on Task~A. Although $U_{\mathrm{occ}}$ is an input to $U_{\mathrm{pred}}$, the latter reaches only 0.52--0.66 AUROC on Task~B, showing that fitting for Task~A does not preserve Task~B ranking. The gap is wider in AUPRC and AUSE. Per-scene paired tests confirm both gaps: $U_\mathrm{pred}$ exceeds PRIMU on Task~A by 1.9--4.1 points and $U_\mathrm{occ}$ exceeds PRIMU fov.\ on Task~B by 2.7--4.3, with 95\% intervals excluding zero on every backbone (\cref{sec:supp_sig}). The Task~A ranking also holds on \emph{All} pixels (\cref{tab:supp_taska_mosca}).

\begin{figure}[t]
\centering
\makebox[\columnwidth][c]{%
\makebox[\dimexpr\columnwidth/6\relax][c]{\scriptsize Ground truth}%
\makebox[\dimexpr\columnwidth/6\relax][c]{\scriptsize Prediction}%
\makebox[\dimexpr\columnwidth/6\relax][c]{\scriptsize $|\mathrm{error}|$}%
\makebox[\dimexpr\columnwidth/6\relax][c]{\scriptsize $U_{\mathrm{res}}$}%
\makebox[\dimexpr\columnwidth/6\relax][c]{\scriptsize $U_{\mathrm{pred}}$}%
\makebox[\dimexpr\columnwidth/6\relax][c]{\scriptsize $U_{\mathrm{occ}}$}%
}\\[-1pt]
\includegraphics[width=\columnwidth]
{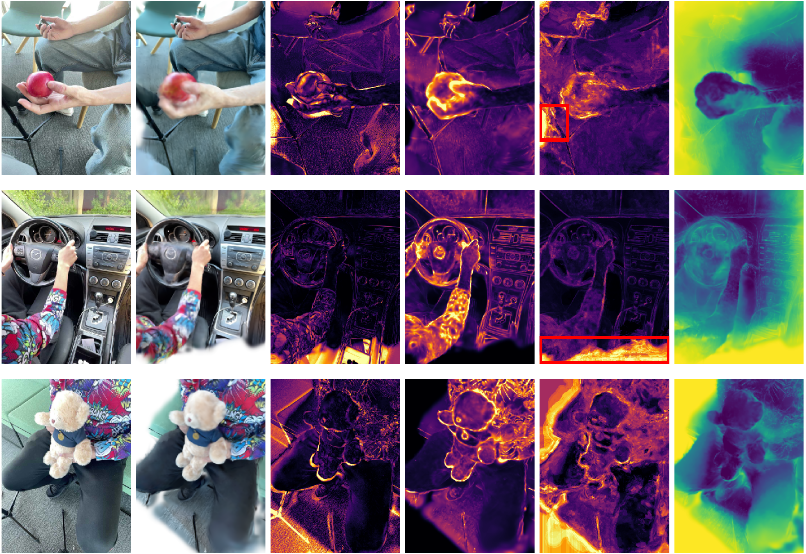}
\caption{Task separation using MoSca on DyCheck cameras. Rows are apple, wheel and teddy. The fused score tracks error more closely than the single residual channel, while $U_{\mathrm{occ}}$ varies smoothly with viewpoint coverage more than with error. Red boxes mark error regions flagged only by $U_{\mathrm{occ}}$ (apple, wheel). Bright colors indicate larger values within each map.}
\label{fig:qualitative-separation}
\end{figure}

The scene-wise Task A analysis on MoSca-DyCheck (Table~\ref{tab:mosca-rendering-auroc}) shows complementary rankings for individual components. $U_{\mathrm{res}}$ leads Task A AUROC on two of the four compared scenes, while $U_{\mathrm{sens}}$ leads on Apple. Individual signals perform differently across scenes, motivating fusion. Figure~\ref{fig:qualitative-separation} provides a qualitative view of these distinct outputs. Here we see that some regions are flagged by $U_{\mathrm{occ}}$ despite not being highlighted by $U_{\mathrm{res}}$ because they were hardly seen during training.

\begin{table}[t]
\centering
\scriptsize
\caption{Task A AUROC$\uparrow$ on four DyCheck~\cite{dycheck} scenes using MoSca~\cite{mosca} on \emph{Covis}. Rows compare the six predictive signals, $U_{\mathrm{occ}}$, and $U_{\mathrm{pred}}$. Among the seven individual components, we highlight \colorbox{bestbg}{\strut \textbf{Best}}, \colorbox{secondbestbg}{\strut Second-best}, and \colorbox{thirdbestbg}{\strut Third-best} values per scene. Scores are reported in $10^{-2}$ units.}
\label{tab:mosca-rendering-auroc}
\resizebox{0.9\columnwidth}{!}{%
\begin{tabular}{@{}lrrrr@{}}

\toprule
Score & Apple & Paper Wind. & Space-Out & Block \\
\midrule
\(U_{\mathrm{res}}\) & 45.4 & \cellcolor{bestbg}\textbf{68.4} & \cellcolor{secondbestbg}61.1 & \cellcolor{bestbg}\textbf{67.9} \\
\(U_{\mathrm{geom}}\) & 43.4 & 52.2 & 57.1 & 54.4 \\
\(U_{\mathrm{motion}}\) & 41.9 & 49.4 & 58.4 & \cellcolor{secondbestbg}65.3 \\
\(U_{\mathrm{sens}}\) & \cellcolor{bestbg}\textbf{56.1} & \cellcolor{thirdbestbg}61.6 & \cellcolor{thirdbestbg}59.3 & 58.4 \\
\(U_{\mathrm{brgb}}\) & \cellcolor{secondbestbg}51.1 & \cellcolor{secondbestbg}63.6 & \cellcolor{bestbg}\textbf{61.4} & \cellcolor{thirdbestbg}61.5 \\
\(U_{\mathrm{bdepth}}\) & 41.0 & 50.3 & 56.9 & 54.6 \\
\(U_{\mathrm{occ}}\) & \cellcolor{thirdbestbg}48.3 & 56.1 & 50.0 & 53.5 \\
\midrule
\(U_{\mathrm{pred}}\) & 63.2 & 69.3 & 62.3 & 69.4 \\
\bottomrule
\end{tabular}
}
\end{table}

\subsection{Support Detection Across Capture Regimes}
\label{sec:n3dv}
\begin{figure*}[!t]
\centering
\makebox[0.9\textwidth][c]{%
\begin{minipage}[b]{0.6615\textwidth}
\centering
\makebox[0.165\linewidth][c]{\scriptsize Ground truth}%
\makebox[0.165\linewidth][c]{\scriptsize Prediction}%
\makebox[0.165\linewidth][c]{\scriptsize $|\mathrm{error}|$}%
\makebox[0.165\linewidth][c]{\scriptsize $U_{\mathrm{pred}}$}%
\makebox[0.165\linewidth][c]{\scriptsize PRIMU}%
\makebox[0.165\linewidth][c]{\scriptsize $U_{\mathrm{res}}$}%
\end{minipage}%
\hspace{0.018\textwidth}%
\begin{minipage}[b]{0.2205\textwidth}
\centering
\parbox[t]{0.5\linewidth}{\centering\scriptsize Non-covisibility\\mask}%
\parbox[t]{0.5\linewidth}{\centering\scriptsize $U_{\mathrm{occ}}$}%
\end{minipage}%
}\\[-1pt]
\includegraphics[width=0.9\textwidth,trim=0pt 0pt 56.58pt 0pt,clip]{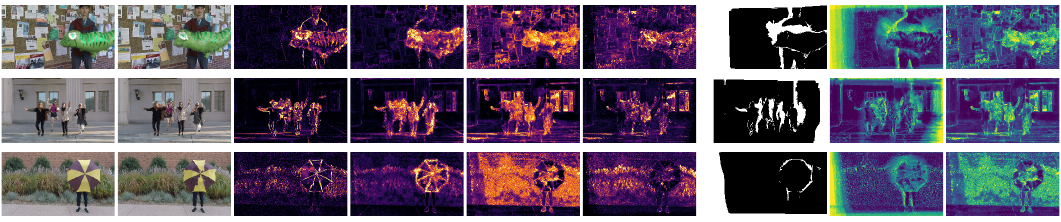}
\caption{NVIDIA Dynamic Scenes maps for Balloon1, Jumping, and
Umbrella in Standard protocol. The error block shows ground truth, prediction, $|\mathrm{error}|$,
$U_{\mathrm{pred}}$, PRIMU, and $U_{\mathrm{res}}$. The support block shows the
non-covisibility mask and $U_{\mathrm{occ}}$.
Maps are percentile-scaled, with brighter colors indicating higher values.}
\label{fig:nvidia-maps}
\end{figure*}

We evaluate NVIDIA Dynamic Scenes~\cite{nvidiady} under sparse (fixed training camera) and standard (viewpoint changing over time) protocols in Table~\ref{tab:nvidia-dynamic-auroc}. We report Task A and Task B AUROC for both protocols, including GraphiXS~\cite{yilmaz2026graphixs} as a frozen-backbone adaptation and PRIMU~\cite{primu} along with PRIMU's fov. feature as a diagnostic. Under the standard protocol, error-ranking and support-detection rankings separate. However, under sparse capture, $U_{\mathrm{pred}}$ approaches $U_{\mathrm{occ}}$ on support detection. Figure~\ref{fig:nvidia-maps} illustrates complementary spatial patterns. PRIMU highlights background texture, while $U_{\mathrm{pred}}$ emphasizes moving objects in these examples, close to the error maps. Despite spatial noise, $U_{\mathrm{occ}}$ highlights regions labeled as poorly supported, including Balloon1's left edge.

\begin{table}[t]
\centering
\scriptsize
\caption{Task A and Task B AUROC on NVIDIA Dynamic Scenes for standard and sparse protocols, reported in $10^{-2}$ units. Predictive fusion and PRIMU use LOSO fitting, with the evaluated scene excluded from training. $^\dagger$PRIMU fov is an internal feature.}
\label{tab:nvidia-dynamic-auroc}
\resizebox{0.9\columnwidth}{!}{%
\begin{tabular}{@{}lrrrr@{}}
\toprule
Score & \multicolumn{2}{c}{Standard} & \multicolumn{2}{c}{Sparse} \\
\cmidrule(lr){2-3} \cmidrule(lr){4-5}
& Task A $\uparrow$ & Task B $\uparrow$
& Task A $\uparrow$ & Task B $\uparrow$ \\
\midrule
PRIMU~\cite{primu} & 73.7 & 43.9 & 68.2 & 80.0 \\
GraphiXS~\cite{yilmaz2026graphixs} & 50.5 & 65.4 & 50.0 & 53.9 \\
\textit{Diag.}
PRIMU fov.$^\dagger$ & 47.9 & 79.5 & 53.0 & 80.5 \\
DUET: $U_{\mathrm{pred}}$ & \textbf{76.8} & 55.6 & \textbf{69.6} & 81.7 \\
DUET: $U_{\mathrm{occ}}$ & 60.2 & \textbf{91.3} & 61.6 & \textbf{83.7} \\
\bottomrule
\end{tabular}
}
\end{table}

\textbf{Why the regimes differ.} Based on the results in NVIDIA, a fixed camera leaves more target-view content unobserved, so missing support can contribute strongly to rendering error and align its ranking with support detection. Varied training viewpoints expose more content, leaving reconstruction errors that support alone cannot explain.

We next ask whether error-ranking scores substitute for support detection under multi-view static camera capture. On six N3DV~\cite{n3dv} scenes, we evaluate Ex4DGS~\cite{ex4dgs} and 4DGS~\cite{wu4dgs} with nested camera subsets, reserving Camera~00 for evaluation and Camera~01 for fitting $U_{\mathrm{pred}}$ and PRIMU~\cite{primu}. Here, Multi-View Stereo depth with a 5\% consistency tolerance defines visibility. With two or more static cameras nearly every held-out pixel is observed at least once, so we use a limited-redundancy label (fewer than two observing cameras), the minimum for triangulation, instead of non-covisibility. Its prevalence falls from 42.3\% with two cameras to 0.92\% with five. In this subset sensitivity analysis, $U_{\mathrm{occ}}$ ranks limited redundancy best across both backbones and camera counts, including at the 5\% rejection operating point (Table~\ref{tab:n3dv_combined}). This suggests that error-ranking scores need not substitute for the support score as redundancy becomes sparse.

\begin{table}[t]
\centering
\scriptsize
\setlength{\tabcolsep}{2pt}
\caption{Limited-redundancy detection on N3DV~\cite{n3dv} for Ex4DGS~\cite{ex4dgs} and 4DGS~\cite{wu4dgs}. Each group gives the training-camera count and positive-label prevalence. AUROC$\uparrow$, AUPRC$\uparrow$, $P=R$ at prevalence$\uparrow$, and Precision/Recall @5\%$\uparrow$ are reported as percentages. PRIMU~\cite{primu} and GraphiXS~\cite{yilmaz2026graphixs} are comparison methods. Scores are reported in $10^{-2}$ units.}
\label{tab:n3dv_combined}
\resizebox{\columnwidth}{!}{%
\begin{tabular}{@{}llrrrrr@{}}
\toprule
\shortstack{Backbone \\ prev.} & Score & AUROC & AUPRC & \shortstack{$P=R$ \\ at prev.} & \shortstack{Precision \\ @5\%} & \shortstack{Recall \\ @5\%} \\
\midrule
Ex4DGS & $U_{\mathrm{pred}}$ & 58.4 & 51.2 & 49.9 & 60.6 & 7.2 \\
2 cam. & $U_{\mathrm{occ}}$ & \textbf{89.7} & \textbf{89.3} & \textbf{78.9} & \textbf{97.8} & \textbf{11.6} \\
(42.3\%) & PRIMU & 58.8 & 53.8 & 51.1 & 67.1 & 8.0 \\
 & GraphiXS & 68.3 & 58.3 & 57.5 & 61.1 & 7.3 \\
\midrule
Ex4DGS & $U_{\mathrm{pred}}$ & 55.6 & 1.0 & 0.5 & 0.6 & 4.6 \\
5 cam. & $U_{\mathrm{occ}}$ & \textbf{85.5} & \textbf{16.5} & \textbf{22.0} & \textbf{11.0} & \textbf{54.4} \\
(0.92\%) & PRIMU & 62.9 & 2.1 & 2.8 & 2.0 & 11.1 \\
 & GraphiXS & 63.9 & 1.3 & 0.3 & 0.4 & 3.0 \\
\midrule
4DGS & DUET: $U_{\mathrm{pred}}$ & 61.6 & 53.2 & 53.1 & 58.9 & 7.0 \\
2 cam. & DUET: $U_{\mathrm{occ}}$ & \textbf{73.6} & \textbf{66.9} & \textbf{62.4} & \textbf{79.5} & \textbf{9.4} \\
(42.3\%) & PRIMU & 56.2 & 48.3 & 47.3 & 48.9 & 5.8 \\
 & GraphiXS & 43.3 & 40.9 & 37.2 & 45.1 & 5.3 \\
\midrule
4DGS & DUET: $U_{\mathrm{pred}}$ & 54.5 & 1.1 & 0.9 & 0.8 & 4.2 \\
5 cam. & DUET: $U_{\mathrm{occ}}$ & \textbf{83.2} & \textbf{14.4} & \textbf{16.0} & \textbf{8.7} & \textbf{40.4} \\
(0.92\%) & PRIMU & 54.2 & 1.2 & 1.0 & 0.9 & 4.6 \\
 & GraphiXS & 48.7 & 0.9 & 0.4 & 0.3 & 2.3 \\
\bottomrule
\end{tabular}

}
\end{table}

\subsection{Decision Quality}
\label{sec:other_results}

\begin{table}[t]
\centering
\scriptsize
\caption{Error-based selective prediction and support-aware rejection on
MoSca in DyCheck. AURC is reported in $10^{-2}$ units. Oracle uses true error for selective prediction and ground-truth
support labels for recall, while Random averages five random orderings.}
\label{tab:final-selective}
\resizebox{\columnwidth}{!}{%
\setlength{\tabcolsep}{2.5pt}
\renewcommand{\arraystretch}{0.98}
\begin{tabular}{@{}lrrrrrr@{}}
\toprule

Score & AURC$\downarrow$ & \shortstack{Gap  \\closed$\uparrow$}
& \shortstack{PSNR @ \\ 50\%$\uparrow$} & \shortstack{PSNR @ \\ 20\% $\uparrow$}
& \shortstack{Recall @ \\20\% $\uparrow$} & \shortstack{Recall @ \\30\% $\uparrow$} \\
\midrule
Oracle & 3.10 & 100\% & 31.3 & 36.9 & .819 & .924 \\
Random & 7.18 & 0\% & 19.7 & 19.7 & .200 & .300 \\
PRIMU~\cite{primu} & 5.08 & 51\% & 23.9 & 25.8 & .447 & .539 \\
PRIMU fov.* & 7.30 & $-3\%$ & 19.6 & 19.0 & .660 & .766 \\
$U_{\mathrm{res}}$ (ours) & 5.32 & 46\% & 23.1 & 23.7 & .208 & .294 \\
\midrule
DUET: $U_{\mathrm{occ}}$ & 6.43 & 18\% & 20.9 & 22.7 & \textbf{.694} & \textbf{.798} \\
DUET: $U_{\mathrm{pred}}$ & \textbf{4.87} & \textbf{57\%} & \textbf{24.7} & \textbf{26.5} & .415 & .515 \\
\bottomrule
\end{tabular}
}
\end{table}

We test whether the predictive-error and support outputs support different decisions by
rejecting inaccurate predictions and poorly supported regions, respectively.

\textbf{Abstention and support-based rejection.}
For error-based selective prediction, we reject the highest-scoring pixels and measure retained RGB error using AURC and PSNR at fixed coverage. The Gap closed measures improvement from random toward oracle AURC. For support-based rejection, we measure the fraction of non-covisible pixels removed at a fixed rejection budget, using all valid pixels. Table~\ref{tab:final-selective} shows that $U_{\mathrm{pred}}$
achieves the best AURC and retained-pixel PSNR, while $U_{\mathrm{occ}}$ achieves the highest support-rejection recall. Thus, the preferred score depends on which pixels the decision should reject.

\textbf{Support-stratified calibration.}
Table~\ref{tab:stpred7-calibration} evaluates predictive-error bounds on all valid
pixels. Predictive scaling produces tighter bounds than a constant
scale at similar empirical coverage, while stratifying calibration by the support
score $U_{\mathrm{occ}}$ improves $U_{\mathrm{pred}}$'s worst-stratum coverage.
The two outputs act together here, with predicted error determining the scale,
while observation support determines the calibration group.

\begin{table}[t]
\centering
\scriptsize
\caption{Split-conformal calibration of predictive-error bounds on MoSca, evaluated on All valid pixels. Support strata use calibration-set $U_{\mathrm{occ}}$ tertiles. Coverage is the fraction of evaluated pixels satisfying $e_p\leq B_\alpha(p)$ within each scene. Worst-stratum coverage is the minimum of the three stratum-specific pixel coverages. Mean bound is mean interval width and the target $1 - \alpha = 0.90$.}
\label{tab:stpred7-calibration}
\resizebox{\columnwidth}{!}{%
\begin{tabular}{@{}llrrr@{}}
\toprule
Scale & Calibration & Coverage & \shortstack{Worst-stratum \\coverage $\uparrow$}
& \shortstack{Mean bound \\width $\downarrow$} \\
\midrule
Constant & Plain & 0.922 & 0.859 & 0.262 \\
 & Support-strat. & 0.930 & 0.924 & 0.256 \\
DUET: $U_{\mathrm{pred}}$ & Plain & 0.925 & 0.886 & \textbf{0.200} \\
 & Support-strat. & \textbf{0.934} & \textbf{0.931} & \textbf{0.200} \\
\bottomrule
\end{tabular}
}
\end{table}

\subsection{View Acquisition}

To test whether observation support predicts the benefit of new views
beyond initial rendering error, we use seven NVIDIA scenes under sparse
capture. Camera~1 supplies the 12 training images, while
camera~2 supplies images for per-scene fusion.
Starting from the same MoSca checkpoint, we compare adding six randomly
selected frames against refining only the original images. Both arms
use 2,000 updates with matched seed and schedule. We define acquisition
benefit as $B=\mathrm{L1}_{\mathrm{control}}-\mathrm{L1}_{\mathrm{acquired}}$, measured on same evaluation pixels. 

We freeze four predicted reliability states before acquisition. For each scene, high predicted error and low support are defined by scores above the 80th percentile of $U_{\mathrm{pred}}$ and the 75th percentile of $U_{\mathrm{occ}}$, respectively, computed on camera~2. Pixels with both high predicted error and low support occupy 18\% of the evaluation images and benefit most (Table~\ref{tab:acq_states}). Because larger initial errors leave more room for improvement, we also compare low-support and supported pixels within initial-error deciles. Low-support pixels gain an additional $17.7\times10^{-3}$ in L1 reduction within predicted-error deciles, and $22.9\times10^{-3}$ within true-error deciles. These results show that support predicts acquisition benefit beyond what is captured by the error prediction, even though support is already an input to that predictor.

Separately, we compare acquisition policies at budgets of 4, 6 and 8 frames, using a shared spatio-temporal diversity rule described in \cref{sec:supp_acq} (Table~\ref{tab:nvidia-dynamic-sparse}). DUET scores are better than random and comparable with other baselines, with \(U_{\mathrm{occ}}\) performing best on initially non-covisible pixels.

\begin{table}[t]
\centering
\scriptsize
\caption{Acquisition benefit on seven NVIDIA-sparse MoSca and six randomly acquired frames. Results average three selection seeds. $B=L1_{\mathrm{control}}-L1_{\mathrm{acquired}}$ and $L1$ in $10^{-3}$ units. States are defined before acquisition. Bottom rows compare support groups within initial-error deciles, with scene-bootstrap 95\% Confidence Intervals.}
\label{tab:acq_states}
\resizebox{0.9\columnwidth}{!}{%
\setlength{\tabcolsep}{4pt}
\small
\begin{tabular}{@{}lcccc@{}}
\toprule
State & Share & Init.\ L1 & $B\uparrow$ & $\Delta$PSNR $\uparrow$ \\
\midrule
Fine              & 59\% & 65  & 13 [7, 20] & +1.69 \\
Wrong, supported  & 9\%  & 127 & 29 [18, 41] & +1.77 \\
Unsupported only  & 14\% & 84  & 20 [13, 29] & +1.83 \\
Both              & 18\% & 219 & 128 [96, 152] & +6.22 \\
\midrule
\multicolumn{2}{@{}l}{Low-support $-$ supported} & $B$ contrast & 95\% CI & Scenes $>0$ \\
\midrule
Pred.-error deciles & & +17.7 & [10.6, 22.2] & 6/7 \\
True-error deciles & & +22.9 & [12.2, 32.6] & 6/7 \\
\bottomrule
\end{tabular}

}
\end{table}

\begin{table}[t]
\centering
\scriptsize
\caption{NVIDIA Dynamic Scenes~\cite{nvidiady} results under the sparse protocol on MoSca~\cite{mosca}. Entries report whole-image / initially non-covisible PSNR (dB)$\uparrow$ at different frame budgets. PRIMU AVS* is PRIMU's active view selection policy.}
\label{tab:nvidia-dynamic-sparse}
\resizebox{\columnwidth}{!}{%
\begin{tabular}{@{}lrrr@{}}
\toprule
Policy & 4 frames & 6 frames & 8 frames \\
\midrule
Random & 20.09 / 20.63 & 20.19 / 20.99 & 20.30 / 21.21 \\
COVER~\cite{coverage} & 19.92 / 20.03 & 19.99 / 20.12 & 20.00 / 20.17 \\
FisherRF~\cite{fisherrf} & 20.21 / 21.10 & 20.51 / 21.39 & 20.53 / 21.60 \\
PRIMU AVS* ~\cite{primu} & 20.34 / 21.02 & 20.44 / 21.19 & 20.49 / 21.34 \\
$U_{\mathrm{pred}}$ & 20.39 / 21.12 & \textbf{20.61} / 21.61 & \textbf{20.64} / 21.62 \\
$U_{\mathrm{occ}}$ & \textbf{20.41} / \textbf{21.30} & 20.57 / \textbf{21.72} & 20.60 / \textbf{21.69} \\
\bottomrule
\end{tabular}

}
\end{table}

\section{Limitations and Conclusion}
\label{sec:conclusion}

$U_{\mathrm{occ}}$ is a model-dependent proxy for training-view support so it inherits the reconstruction's geometric errors. Predictive fitting needs reference frames, without them, $U_{\mathrm{res}}$ remains an error-ranking alternative. Temporal and viewpoint dependence weaken exchangeability, so conformal coverage is empirical. Although support predicts where new frames help, score-based view selection does not yet improve whole-image PSNR over the other policies. 

DUET separates predictive error from observation support in dynamic Gaussian Splatting. The predictive-error score identifies likely rendering errors, while the observation-support score identifies weakly observed regions and helps predict the benefit of additional views. Together, they inform reliability decisions, including selective prediction, calibration, and view acquisition.

\paragraph{LLM Usage Statement.} The authors used OpenAI's ChatGPT to improve the manuscript's readability, grammar, and spelling. The authors also used Anthropic's Claude to assist with code generation and debugging. However, the authors did not use LLMs to formulate research ideas or hypotheses, design the methodology or experiments, or interpret the results. The authors have verified all AI-generated content and take full responsibility for the work, including any AI-assisted text, code, and other materials.
{
    \small
    \bibliographystyle{ieeenat_fullname}
    \bibliography{main}
}

\twocolumn[{\centering\Large\bfseries Supplementary Material\par\vspace{2em}}]
\appendix
\setcounter{table}{0}\setcounter{figure}{0}
\renewcommand{\thetable}{S.\arabic{table}}
\renewcommand{\thefigure}{S.\arabic{figure}}
\noindent In this supplement, we report the ablations for the support component along with fusion, computational cost, and examples of how the two outputs guide decisions.
For the DyCheck results below, Task A ranks rendering error on covisible pixels, while Task B detects non-covisible pixels among all valid pixels.

\section{Support ablation}
\label{sec:supp_support}

\Cref{tab:supp_support_compact} tests the design of $\Uocc$ on MoSca~\cite{mosca}.
Counting effective observations gives higher support AUROC than counting only frustum hits, summing contributions, or using accumulated opacity alone.
Using only training frames at the query timestamp also reduces performance, which supports accumulating observations across time.
The fixed threshold $\tau=0.1$ reaches 0.907 AUROC, compared with 0.897 to 0.905 for the other tested thresholds between 0.01 and 0.5.
PRIMU fov~\cite{primu} counts training views in which each Gaussian has positive projected radius and composites these counts into the query view. We negate the rendered count so that higher values indicate lower support.
We also compare all six PRIMU directional visibility maps: MAX, SUM and MEAN, each with and without opacity weighting.
These use degree-4 spherical harmonics with $\kappa=8$, and each map is negated to indicate support risk.
The combined-coverage row fits HGBR to rendering residuals using the count and all six directional maps, following PRIMU's error-supervised readout.
$\Uocc$ gives the highest mean support AUROC among the tested variants, while PRIMU fov is the strongest PRIMU coverage score in this comparison at 0.864 AUROC.
We therefore report it separately from the fused PRIMU error score when comparing support detection.

\begin{table}[t]\centering\small
\caption{Support component ablation on MoSca~\cite{mosca}, seven DyCheck scenes. AUROC is reported in $10^{-2}$ units. Wins count scenes where each alternative exceeds $\Uocc$ on matched pixels. Design and threshold rows use 20,000 pixels per frame, while PRIMU rows use all valid pixels.}
\label{tab:supp_support_compact}
\begin{adjustbox}{max width=\linewidth}
\begin{tabular}{@{}lrr@{}}\toprule
Score & AUROC$\uparrow$ & Wins \\ \midrule
\multicolumn{3}{l}{Support design ablations} \\
Frustum count (centre in image) & 87.9 & 1/7 \\
Soft contribution $\sum_t c_i(t)$ & 76.1 & 0/7 \\
Accumulated opacity (no training views) & 78.2 & 0/7 \\
Same-time frames only (window $\pm0$) & 80.5 & 0/7 \\
\midrule
\multicolumn{3}{l}{PRIMU~\cite{primu} coverage baselines} \\
PRIMU fov & 86.4 & 0/7 \\
PRIMU MAX & 68.7 & 0/7 \\
PRIMU MAX (no opacity) & 72.4 & 0/7 \\
PRIMU SUM & 46.7 & 0/7 \\
PRIMU SUM (no opacity) & 47.2 & 0/7 \\
PRIMU MEAN & 71.1 & 0/7 \\
PRIMU MEAN (no opacity) & 74.0 & 0/7 \\
PRIMU combined coverage (HGBR) & 64.7 & 0/7 \\
\midrule
\multicolumn{3}{l}{$\Uocc$, Contribution threshold} \\
$\tau=0.01$ & 89.7 & 1/7 \\
$\tau=0.05$ & 90.5 & 1/7 \\
\textbf{$\tau=0.1$} & \textbf{90.7} & -- \\
$\tau=0.5$ & 89.9 & 1/7 \\
$\tau=1.0$ & 88.1 & 1/7 \\
\bottomrule\end{tabular}\end{adjustbox}
\end{table}

\paragraph{Support-label construction.}
DyCheck uses the official covisibility masks. For NVIDIA, we use a DyCheck-style correspondence-based rule using RAFT-large~\cite{raft} with 20 updates to compute forward and backward flow between each evaluation image and the 12 original training images.
Let $\mathbf f$ be forward flow and $\mathbf b'$ the backward flow sampled bilinearly at the corresponding location.
We reject correspondences when
\begin{equation}
\|\mathbf f+\mathbf b'\|^2>
0.01\bigl(\|\mathbf f\|^2+\|\mathbf b'\|^2\bigr)+0.5.
\end{equation}
A pixel is covisible when its consistent-match count exceeds $\max(5,\lfloor0.1N\rfloor)$ for $N$ training images, requiring at least six matches here.
Task B marks the remaining valid pixels positive.
For N3DV~\cite{n3dv}, we back-project target pixels using separate MVS depth and test their visibility in the selected training cameras.
Depth agreement requires $|D-z|/\max(D,z)\leq0.05$, where $D$ is sampled training-camera depth and $z$ is projected depth.
The limited-redundancy target marks pixels observed by fewer than two distinct training cameras positive, with invalid target depths excluded and the same labels used across backbones. Score directions are fixed before evaluation and are never reversed using test labels.

\section{Fusion component ablation}
\label{sec:supp_fusion}

$\Ures$ is a strong error ranker, but it is fitted to training-view residuals and may miss errors that emerge from new viewpoints.
We therefore combine it with interpretable signals of parameter constraint, deformation sensitivity, temporal variation and observation support, each describing a different aspect of reconstruction reliability.
These signals provide complementary information for predicting held-out rendering error, while spatial and temporal context describe how their responses vary locally.

\Cref{tab:supp_feature_ablation} compares input groups and alternative regressors, using the same fitting frames and evaluation pixels across all rows.
The contextual $\Ures$+$\Uocc$ model recovers most of the full model's gain and requires no stochastic passes.
On MoSca, the full model raises AUROC from 0.679 to 0.690 and lowers AUSE from 0.234 to 0.223 compared with the contextual residual-and-support model.
Including $\Uocc$ improves the full model, while its separate map remains available for support decisions.
AUSE measures the error-sparsification gap to the oracle ranking, with lower values indicating a smaller gap.
Compared with HGBR fitted to $\Ures$ alone, the full model gives better AUSE (0.223 versus 0.275) and AUROC (0.690 versus 0.654).
With the full inputs, HGBR reaches 0.690 AUROC, compared with 0.675 for an MLP and 0.683 for a CNN.
The MLP uses two hidden layers of 128 and 64 units, while the CNN uses five convolutional layers with 64 channels and dilations of 1, 2, 4, 8 and 1.
Both minimise squared error using Adam with learning rate $10^{-3}$. The MLP uses 4,000 updates of 4,096 pixels, while the CNN uses 3,000 updates of four $128\times128$ crops.
We retain HGBR, which gives the best mean AUROC and AUSE among these configurations.

\begin{table}[t]\centering\small
\caption{Fusion ablation on MoSca, DyCheck, using matched fitting frames and covisible evaluation pixels. The component-ablation rows use HGBR. Full inputs contain the 45 context features and $\Uocc$. Render-only context uses luminance, opacity and flow. Both metrics are in $10^{-2}$ units.}
\label{tab:supp_feature_ablation}
\begin{adjustbox}{max width=\linewidth}
\begin{tabular}{@{}lrr@{}}\toprule
Inputs & AUROC$\uparrow$ & AUSE$\downarrow$ \\ \midrule
\multicolumn{3}{l}{Alternative regressors and inputs} \\
Non-negative least squares, seven channels & 61.9 & 29.7 \\
MLP, full inputs & 67.5 & 24.0 \\
CNN, full inputs & 68.3 & 23.6 \\
HGBR, render-only context & 68.2 & 23.3 \\
\midrule
\multicolumn{3}{l}{HGBR} \\
$\Ures$ only & 65.4 & 27.5 \\
$\Ures$, $\Uocc$ & 66.5 & 25.9 \\
Context of $\Ures$ + $\Uocc$ & 67.9 & 23.4 \\
Six channels + $\Uocc$ & 68.7 & 22.9 \\
DUET: $\Upred$ & \textbf{69.0} & \textbf{22.3} \\
\bottomrule\end{tabular}\end{adjustbox}

\end{table}

\paragraph{Direction of the sensitivity score.}
$U_{\mathrm{sens}}$ uses rendering curvature as a measure of constraint, following the inverse-information interpretation of FisherRF~\cite{fisherrf}.
Large curvature means that a small parameter change strongly affects the training renders, while small curvature indicates a weakly constrained parameter.
We therefore assign higher uncertainty to lower curvature, rather than treating high sensitivity as high error.
Specifically, if $f_i\in[0,1]$ is the percentile-scaled log curvature, the rendered primitive value is $\exp(2(1-f_i))$.

\section{Comparison with PRIMU and the pixel set}
\label{sec:supp_sig}

\paragraph{Paired comparisons.}
\Cref{tab:supp_paired} reports each scene's difference from PRIMU on MoSca, using the fused PRIMU score for Task A and PRIMU fov for Task B.
$\Upred$ performs better than PRIMU on Task A and $\Uocc$ performs better than PRIMU fov on Task B in all seven scenes (exact two-sided Wilcoxon $p=.016$ for both).
Tests use seven scene-level differences, with one reconstruction and one regressor seed per scene.

\begin{table}[t]\centering\small
\caption{Per-scene AUROC differences on MoSca, DyCheck, in $10^{-2}$ units. Task A uses covisible pixels. Task B uses all valid pixels and compares with the standalone PRIMU fov. Positive values favour DUET. Wilcoxon tests are two-sided and exact over the seven scenes.}
\label{tab:supp_paired}
\begin{adjustbox}{max width=\linewidth}
\begin{tabular}{@{}lrr@{}}\toprule
\multirow{2}{*}{Scene} & Task A & Task B \\
 & $\Upred-$PRIMU & $\Uocc-$PRIMU fov \\ \midrule
Apple & +3.3 & +6.7 \\
Paper-windmill & +2.7 & +9.1 \\
Teddy & +0.9 & +0.2 \\
Spin & +4.6 & +6.0 \\
Space-out & +0.4 & +3.4 \\
Wheel & +0.7 & +1.2 \\
Block & +0.3 & +3.8 \\
\midrule
Mean & +1.9 & +4.3 \\
Scenes won & 7/7 & 7/7 \\
Wilcoxon $p$ & 0.016 & 0.016 \\
\bottomrule\end{tabular}\end{adjustbox}

\end{table}

\paragraph{Covisible versus all pixels.}
\Cref{tab:supp_taska_mosca} uses the same fitted models and evaluation frames for both pixel sets.
The binary error target is recomputed from the median error within each population.
$\Upred$ remains the strongest error ranker under AUROC and AUSE, exceeding PRIMU in 7/7 scenes on all pixels as well.
Including non-covisible pixels reduces the ranking performance of $\Ures$.
This shows why error ranking should state whether unsupported pixels are included.

\begin{table}[t]\centering\small
\caption{Task A with both \emph{Covis.} and \emph{All} on MoSca~\cite{mosca}-DyCheck. Scores are reported in $10^{-2}$ units.}
\label{tab:supp_taska_mosca}
\begin{adjustbox}{max width=\linewidth}
\begin{tabular}{@{}lrrrr@{}}\toprule
\multirow{2}{*}{Score} & \multicolumn{2}{c}{Covis.} & \multicolumn{2}{c}{All} \\
\cmidrule(lr){2-3}\cmidrule(lr){4-5}
 & AUROC$\uparrow$ & AUSE$\downarrow$ & AUROC$\uparrow$ & AUSE$\downarrow$ \\ \midrule
Ensemble & 65.3 & 27.4 & 63.0 & 45.8 \\
PH-Dropout~\cite{sun2024ph} & 63.6 & 31.5 & 59.7 & 55.0 \\
UA-4DGS~\cite{4dgswild} & 62.0 & 33.3 & 55.9 & 59.8 \\
BayesRays~\cite{bayesrays} & 39.5 & 69.6 & 37.2 & 85.4 \\
FisherRF~\cite{fisherrf} & 39.5 & 70.2 & 37.3 & 84.7 \\
USplat4D~\cite{usplat4d} & 55.9 & 40.1 & 51.9 & 61.0 \\
GraphiXS~\cite{yilmaz2026graphixs} & 55.4 & 39.5 & 59.2 & 34.0 \\
PPU~\cite{predictiveunc} & 62.2 & 32.0 & 67.5 & 26.1 \\
PRIMU~\cite{primu} & 67.2 & 25.1 & 70.0 & 21.9 \\
$\Ures$ & 66.2 & 27.7 & 60.5 & 57.1 \\
DUET: $\Upred$ & \textbf{69.0} & \textbf{22.3} & \textbf{71.9} & \textbf{19.5} \\

\bottomrule\end{tabular}\end{adjustbox}

\end{table}

\section{Computational cost on MoSca}
\label{sec:supp_time}

DUET is a post-hoc reliability analysis framework applied to a frozen reconstruction.
Its full predictive output uses additional probe renders and temporal context, so the runtime below measures reliability analysis rather than real-time rendering.

\Cref{tab:supp_timing_compact} measures DyCheck Apple at $480\times360$ resolution with 352,731 Gaussians and 475 training images.
GPU measurements use an RTX~5090, the median of three runs, and 60 query frames after five warm-up frames.
CPU measurements use an AMD Ryzen~9 9950X3D with 32 threads and 40 query frames.
Fusion fitting uses 10,000 sampled pixels per fitting frame, while prediction evaluates every pixel of a query image.

\begin{table}[t]\centering\small
\caption{DUET runtime on MoSca, DyCheck Apple. Query time includes the main RGB render and all uncertainty components.}
\label{tab:supp_timing_compact}
\begin{adjustbox}{max width=\linewidth}
\begin{tabular}{@{}lcr@{}}\toprule
Component & Device & Time \\ \midrule
\multicolumn{3}{l}{One-time processing per scene} \\
$\Ures$ fitting & GPU & 42 s \\
Sensitivity statistics & GPU & 17.5 s \\
Support counts & GPU & 4.3 s \\
Fusion fitting & CPU & 1.6 s \\
\textbf{Scene total} & & \textbf{66 s} \\
\midrule
\multicolumn{3}{l}{Per query frame} \\
Main RGB render & GPU & 6.7 ms \\
$\Ures$, $U_{\mathrm{sens}}$, $\Uocc$ renders & GPU & 9.4 ms \\
Motion and geometry, 10 stochastic passes & GPU & 66.4 ms \\
Temporal bands and context & CPU & 91.4 ms \\
Fusion prediction & CPU & 55.5 ms \\
\textbf{Query total including RGB} & & \textbf{229 ms} \\
\bottomrule\end{tabular}\end{adjustbox}

\end{table}

The one-time DUET processing takes about 66 seconds, including $\Ures$ fitting, sensitivity statistics, support counts and fusion fitting.
The full query costs about 230\,ms including the RGB render, with the ten stochastic passes, context extraction and fusion accounting for most of this cost.
Temporal-band computation time is averaged across frames in the rendered sequence, and previous-frame maps are reused during sequence processing.
For $N$ sequential query frames, the measured components give an approximate cost of $66+0.230N$ seconds after reconstruction.
For example, the component timings give an estimated 115 seconds for 212 frames.
MoSca's reconstruction of Apple takes 25.8 minutes on the same machine, including preprocessing and camera estimation.
The contextual $\Ures$+$\Uocc$ model takes 113\,ms per query in a separate timing run, compared with 220\,ms for the full model in that run.
It uses the spatial context of $\Ures$, its flow-aligned change from the previous frame and $\Uocc$, without $U_{\mathrm{sens}}$, the stochastic passes or the temporal bands, so its one-time processing comprises $\Ures$ fitting, support counts and fusion fitting, and it uses only the current and previous frames.
The full predictor is an offline output because its temporal bands use neighbouring frames on both sides of the query.

\section{Four reliability states}
\label{sec:supp_routing}

\begin{figure*}[t]\centering
\includegraphics[width=.86\linewidth]{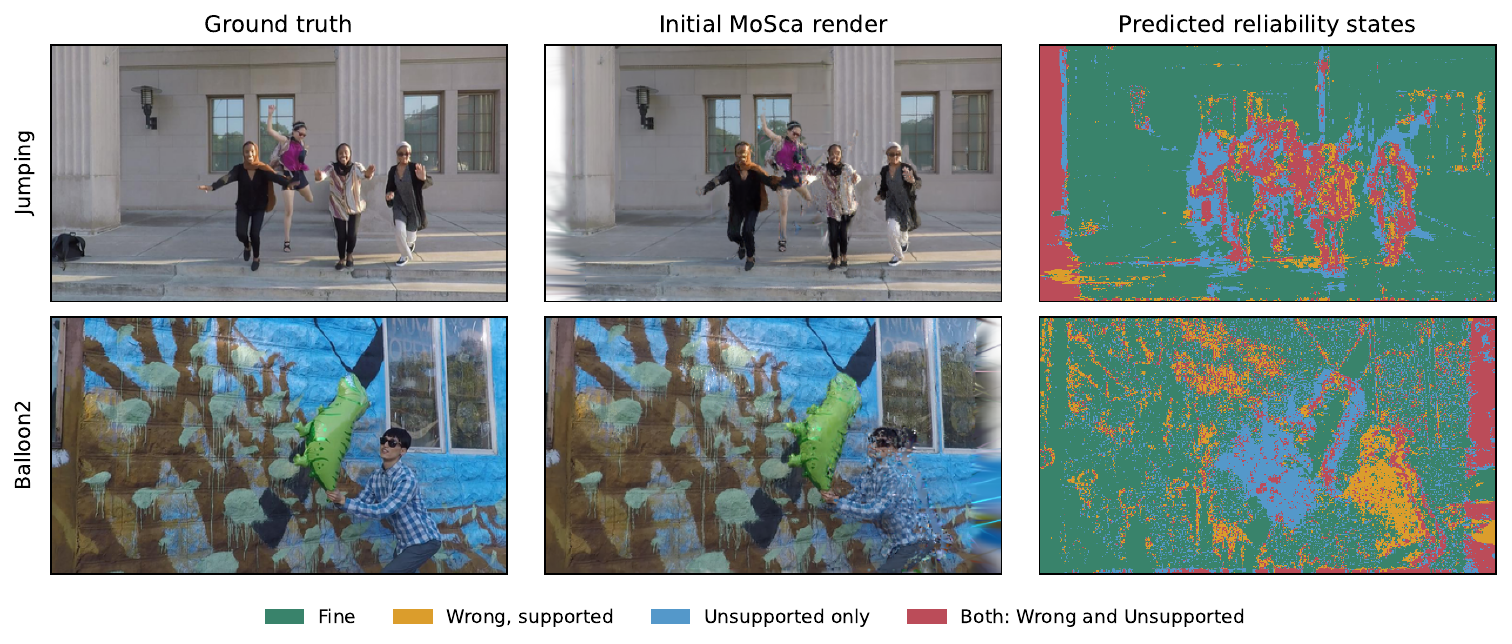}
\caption{Ground truth, initial MoSca renders and the four predicted states on Jumping and Balloon2, NVIDIA sparse protocol, camera~4 at time~5.
The same camera~2 thresholds used in the acquisition-benefit analysis define the states.}
\label{fig:supp_routing}
\end{figure*}

This section uses the NVIDIA Dynamic Scenes sparse protocol of the main paper's acquisition analysis: MoSca reconstructions trained on the 12 images of camera~1, evaluated on cameras 4, 8 and 12 (\cref{sec:supp_acq}).
The two outputs can be read together as four predicted states, shown in \cref{fig:supp_routing,tab:supp_states}.
\emph{Fine} means low predicted error and low support risk. \emph{Wrong, supported} means high predicted error and low support risk.
\emph{Unsupported only} means low predicted error and high support risk. \emph{Both: Wrong and Unsupported} means high predicted error and high support risk.
These states let us consider rendering error and limited observation support separately when deciding how to respond: high predicted error motivates inspecting the reconstruction, while low support motivates considering additional observations, even when the predicted error is low.

\begin{table}[t]\centering\small
\caption{The four initial states and mean acquisition benefit under random selection of six frames, NVIDIA sparse protocol (MoSca, seven scenes). Benefit is the L1 reduction relative to refinement without new images, in $10^{-3}$ units.}
\label{tab:supp_states}
\begin{adjustbox}{max width=\linewidth}
\begin{tabular}{@{}lrrr@{}}\toprule
Predicted state & Error & Support risk & Benefit $B$ \\ \midrule
Fine & Low & Low & 13.3 \\
Wrong, supported & High & Low & 29.1 \\
Unsupported only & Low & High & 20.2 \\
Both: Wrong and Unsupported & High & High & 127.5 \\
\bottomrule\end{tabular}\end{adjustbox}

\end{table}

\paragraph{Reading the examples.}
In Jumping, the strip at the left edge has high predicted support risk and renders as a white smear (L1 0.31), so it is Both: Wrong and Unsupported, while the static facade is Fine and the moving people mix Unsupported only (L1 0.05) with Both: Wrong and Unsupported (L1 0.12).
In Balloon2, the right edge again has high predicted support risk and renders as a smear (L1 0.15) and is mostly Both: Wrong and Unsupported (63\%). The person's plaid shirt is the main Wrong, supported region (40\% of its pixels, L1 0.12): it has low predicted support risk, but its fine texture renders blurred. The area crossed by the moving balloon and arm is largely Unsupported only (40\%), rendering plausibly despite weak support (L1 0.07), while most of the painted wall is Fine.

For each scene, thresholds are the 80th percentile of initial $\Upred$ and the 75th percentile of initial $\Uocc$ on camera~2.
We transfer the thresholds unchanged to evaluation views, so state proportions need not equal the calibration percentiles.
Under six-frame random acquisition, the largest benefit occurs where both warnings are high.
Benefit reflects both initial error and support, rising from 13.3 for Fine to 20.2 for Unsupported only within the low predicted-error group.
Within the high predicted-error group, it rises from 29.1 for Wrong, supported to 127.5 for Both: Wrong and Unsupported, all in $10^{-3}$ L1 units.
Wrong, supported has greater raw benefit than Unsupported only because it starts from higher initial error (L1 127 against 84, in $10^{-3}$ units).
Comparing support levels at similar initial error isolates the effect of support, so we use the finer decile analysis below.
Within predicted-error deciles, low-support pixels gain $17.7\times10^{-3}$ more L1 reduction than supported pixels
(95\% scene-bootstrap CI $[10.6,22.2]\times10^{-3}$, positive in 6/7 scenes).
The true-error-conditioned difference is $22.9\times10^{-3}$.
This supports observation support as a predictor of where new evidence helps beyond the scalar error prediction.

\section{View acquisition policy}
\label{sec:supp_acq}

\paragraph{Setup.}
The seven NVIDIA Dynamic Scenes~\cite{nvidiady} start from sparse MoSca reconstructions trained on the 12 images of camera~1.
Camera~2 supplies per-scene fusion supervision for acquisition, unlike the leave-one-scene-out fitting used in the main NVIDIA ranking experiment.
Candidates are camera-time pairs from cameras 3, 5, 6, 7, 9, 10 and 11 at times 0 to 11, excluding $t=c-1$ from each camera to leave 77 candidates.
Cameras 4, 8 and 12, with the same excluded pairs, provide 33 evaluation images.
Each budget of 2, 4, 6 or 8 frames starts independently from the same checkpoint and uses 2,000 refinement updates.
The original training images remain available during refinement, and non-covisibility masks are fixed from the initial observations.

\paragraph{Selection.}
For selected frames $S$, a score-based policy chooses
\begin{equation}
 i^\star=\arg\max_{i\notin S}u_i(S)\,g_i(S),\qquad
 g_i(S)=\tfrac12+\tfrac12\min_{j\in S}d_{ij},
\end{equation}
where $d_{ij}$ equally weights normalised camera-centre distance and timestamp separation $|t_i-t_j|/11$.
Camera distance is divided by the largest candidate-pair distance and $g_i(\emptyset)=1$.
For $\Upred$, utility is the mean predicted error over the candidate render.
For $\Uocc$, utility is $1+\mathrm{mean}(\Uocc)$, a nonnegative support deficit whose counts are updated using the predicted contributions of each selected frame before the next choice.
No candidate reference image is used for selection.
The diversity term is shared by score-based policies, while diversity alone sets $u_i=1$.
Uniform random selection is averaged over three selection seeds.

\paragraph{Policy adaptations.}
PRIMU AVS~\cite{primu} uses its original directional coverage utility for active view selection.
FisherRF uses information gain under a diagonal curvature approximation~\cite{fisherrf}.
COVER uses the coverage criterion~\cite{coverage}, evaluated on the frozen dynamic geometry.

\paragraph{Control and robustness.}
The six-frame control refines only the original 12 images with the same 2,000 updates, seed and schedule.
Benefit is $B=\mathrm{L1}_{\mathrm{control}}-\mathrm{L1}_{\mathrm{acquired}}$ on identical pixels.
Predicted-error decile boundaries come from camera~2, while true-error deciles are defined within each evaluation frame.
Repeating refinement with three seeds gives a standard deviation of at most 0.02\,dB in mean PSNR,
compared with 0.15\,dB across random frame selections.

\section{Baseline implementation details}
\label{sec:supp_baselines}

Each baseline reads the same frozen reconstruction and is evaluated on matched frames, poses and pixels.
These are adaptations to dynamic backbones rather than comparisons between separately trained reconstruction methods.

\begin{itemize}[leftmargin=*,itemsep=2pt]
\item \textbf{PRIMU}~\cite{primu} accumulates primitive error and visibility statistics after deformation at each training time.
Its four rendered features feed the HGBR, with held-out frames for fitting supervision. Its standalone count is evaluated as PRIMU fov.
\item \textbf{PH-Dropout}~\cite{sun2024ph} removes Gaussian opacity in ten stochastic passes.
The dropout ratio is selected on training images as the first tested ratio giving a 1\% SSIM loss, and the score is RGB standard deviation.
\item \textbf{BayesRays}~\cite{bayesrays} uses a $32^3$ spatial perturbation grid and a post-hoc Laplace approximation.
Perturbations act before the 4DGS deformation network and on warped positions in MoSca and WorldTree. The score is the square root of summed axis variances.
\item \textbf{FisherRF}~\cite{fisherrf} accumulates diagonal rendering curvature over training frames for position, rotation, scale, opacity and colour.
The primitive score is $1/(H_i+\lambda)$, with $\lambda$ equal to 1\% of median positive curvature.
\item \textbf{PPU}~\cite{predictiveunc} fits a degree-3 spherical-harmonic uncertainty channel on training RGB with 3,000 Adam updates,
learning rate 0.0025 and the original 0.8/0.2 L1 and D-SSIM loss. Viewing directions use deformed Gaussian centres.
\item \textbf{GraphiXS}~\cite{yilmaz2026graphixs} uses the released likelihood kernel on deformed snapshots with native motion disabled.
The DyCheck adaptation uses $\nu=10^4$ and composites inverse likelihood $1/(1+L)$ as risk.
\item \textbf{UA-4DGS}~\cite{4dgswild} maps accumulated training-ray blending weights through an inverse sigmoid,
centred on their median and scaled by their half-interquartile range.
\item \textbf{USplat4D}~\cite{usplat4d} uses its contribution-based uncertainty on the frozen backbone.
\end{itemize}

\end{document}